# Sociotechnical epidemiology: a proposed glossary for population-based inquiry and governance

RCID **Nikolay Lipskiy** [1, *], RCID **Stephen V. Flowerday** [2] **and** RCID **Dmitri Kharchevnikov** [3]

[1] Center for Applied Medical AI (CAMA), Atlanta, USA; nick.lipskiy@camahealth.org,
[2] Augusta University, School of Computer and Cyber Sciences, Augusta, USA; sflowerday@augusta.edu
[3] Great Falls College, Montana State University, Great Falls, MT, USA; dkharchevnikov@gfcmsu.edu
***** Correspondence: Nikolay Lipskiy, nick.lipskiy@camahealth.org

## Abstract

Epidemiological approaches have been applied to technological phenomena, including computer viruses, ransomware and artificial intelligence (AI), but the terminology used is not consistently defined. This glossary proposes sociotechnical epidemiology (STE) as a field of population-based inquiry and practice that integrates epidemiological reasoning with the sociotechnical systems tradition. It defines 13 selected concepts, including sociotechnical systems, STE and its proposed fields of cyber epidemiology and AI epidemiology, digital epidemiology, populations of sociotechnical units, informatics, digital mission engineering and prevention frameworks. Terminology development followed a concept-oriented approach informed by ISO 704. Definition provenance, source locators and authors’ conceptual contributions are documented, distinguishing established concepts from proposed concepts and adopted, adapted or synthesized formulations. The glossary positions evidence as informing, rather than replacing, ethical, legal and political judgment. It offers a shared vocabulary for critical examination, application and refinement, not a standardized terminology.

## Purpose of this glossary

The sociotechnical systems tradition, originating in studies of work organizations [1], recognizes social and technical subsystems as interdependent parts of open systems [2,3]. It encompasses diverse sociotechnical relationships and both instrumental and humanistic outcomes [4]. Evaluating these outcomes remains challenging, particularly when success criteria differ among stakeholders and other factors influence observed effects [3]. In health services, digital system availability supports continuity of care, while artificial intelligence (AI) integration raises questions about data governance, workforce preparedness and legal and ethical arrangements [5,6,7].

Epidemiology offers complementary concepts for investigating the distribution and determinants of health-related states and events in specified populations and evaluating interventions [8]. Epidemiological approaches have already been applied to technological phenomena, from computer virus models [9] to operational cyber epidemiology for ransomware [10] and the epidemiology of AI and human health [11]. The AI epidemiology proposed here extends beyond human health to include technical and organizational phenomena. Digital epidemiology emphasizes the use of digital data [12], whereas cyber epidemiology and AI epidemiology are positioned within sociotechnical epidemiology in the proposed framework and distinguished by the phenomena studied. These orientations may overlap where the health-related scope of digital epidemiology applies.

Previous glossaries in the Journal of Epidemiology & Community Health provide complementary conceptual foundations. Social epidemiology explicitly investigates social determinants of population health distributions [13], while the glossary of health inequalities clarifies concepts used to characterize differences in health [14]. The glossary for public health surveillance in the age of data science addresses emerging data sources and analytical methods [15]. The present glossary addresses a complementary question: how to investigate the distribution and determinants of states and events across populations of interacting human, organizational and technical elements of sociotechnical systems, including their consequences for human health and well-being. Supplementary Table S2 summarizes these conceptual relationships and distinctions.

We propose sociotechnical epidemiology (STE) as a field of population-based inquiry and practice integrating epidemiological reasoning with the sociotechnical systems tradition. The sociotechnical perspective examines how relationships among people, organizations and technologies help explain event distributions and intervention effects. In hospitals, this includes how technical conditions and organizational responses shape continuity of care. This connects technical events with the provision of health services, even where patient outcomes are not measured. This glossary contributes a shared vocabulary for investigating states, events, determinants and intervention effects across populations of sociotechnical systems or their human, organizational or technical elements. Figure 1 illustrates selected relationships among STE, governance and sociotechnical systems and populations. Within the proposed framework, human health and well-being provide a shared ultimate purpose and normative orientation; individual investigations need not measure direct health outcomes. Scientific evidence informs, rather than replaces, ethical, legal and political judgment.

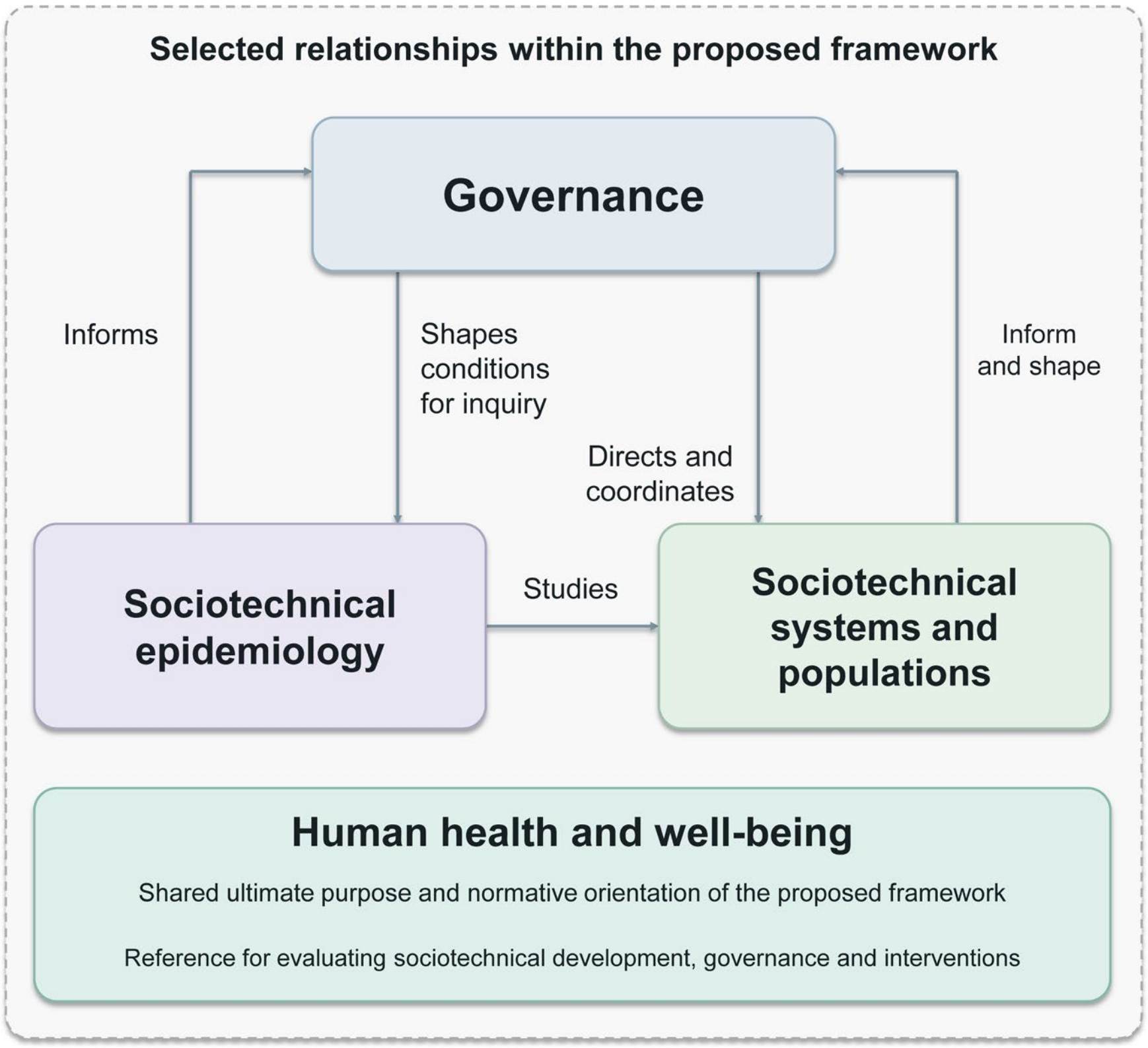

**Figure 1. Selected relationships within the proposed sociotechnical epidemiology framework.**

STE studies the distribution and determinants of states and events in specified populations of sociotechnical systems or their human, organizational or technical elements and evaluates intervention effects, including intended and unintended consequences. Its evidence informs governance, which shapes the conditions for inquiry and directs and coordinates actions and interventions affecting sociotechnical systems and populations. System conditions, population characteristics, stakeholder needs and operational experience, in turn, inform and shape governance. Human health and well-being are presented separately because they constitute the shared ultimate purpose and normative reference for evaluating sociotechnical development, governance and interventions, rather than an additional functional component. Arrows indicate selected functional relationships, not demonstrated causal effects or a comprehensive theoretical architecture.

## Development of the glossary

The 13 concepts were selected to provide a foundational vocabulary for population-based inquiry into sociotechnical phenomena and the application of findings to prevention, control and governance. Health, epidemiology and sociotechnical system provide the foundations; the four field entries distinguish what is studied from the data used. The population entry specifies what is counted and the denominator, while AI as a systemic determinant identifies a proposed influence on events and outcomes. Informatics and digital mission engineering connect findings with information systems and intervention design; prevention and preparedness frameworks organise their application.

Terminology development followed a concept-oriented approach informed by ISO 704, drawing on the methodological provisions of the 2000 edition and the accessible portions of the 2022 edition [16,17]. The approach involved scope specification and concept selection, analysis of concepts and characteristics, identification of concept relations and positions, formulation and evaluation of definitions, and term selection, confirmation or formation. Terminology is documented and presented as individual entries and a coordinated vocabulary. Figure 2 summarizes this iterative process.

Supplementary Table S1 records the editions and supporting passages examined and identifies any outstanding source checks. Definitions were adopted, adapted, synthesized or proposed according to their relationship to the source material. Authors’ conceptual extensions were distinguished from established source formulations. Table 1 presents the selected concepts; Supplementary Table S1 documents definition provenance, supporting source content, available source locators, authors’ conceptual contributions and verification status. Table 2 compares STE with related fields, highlighting their distinctive orientations and overlapping scopes.

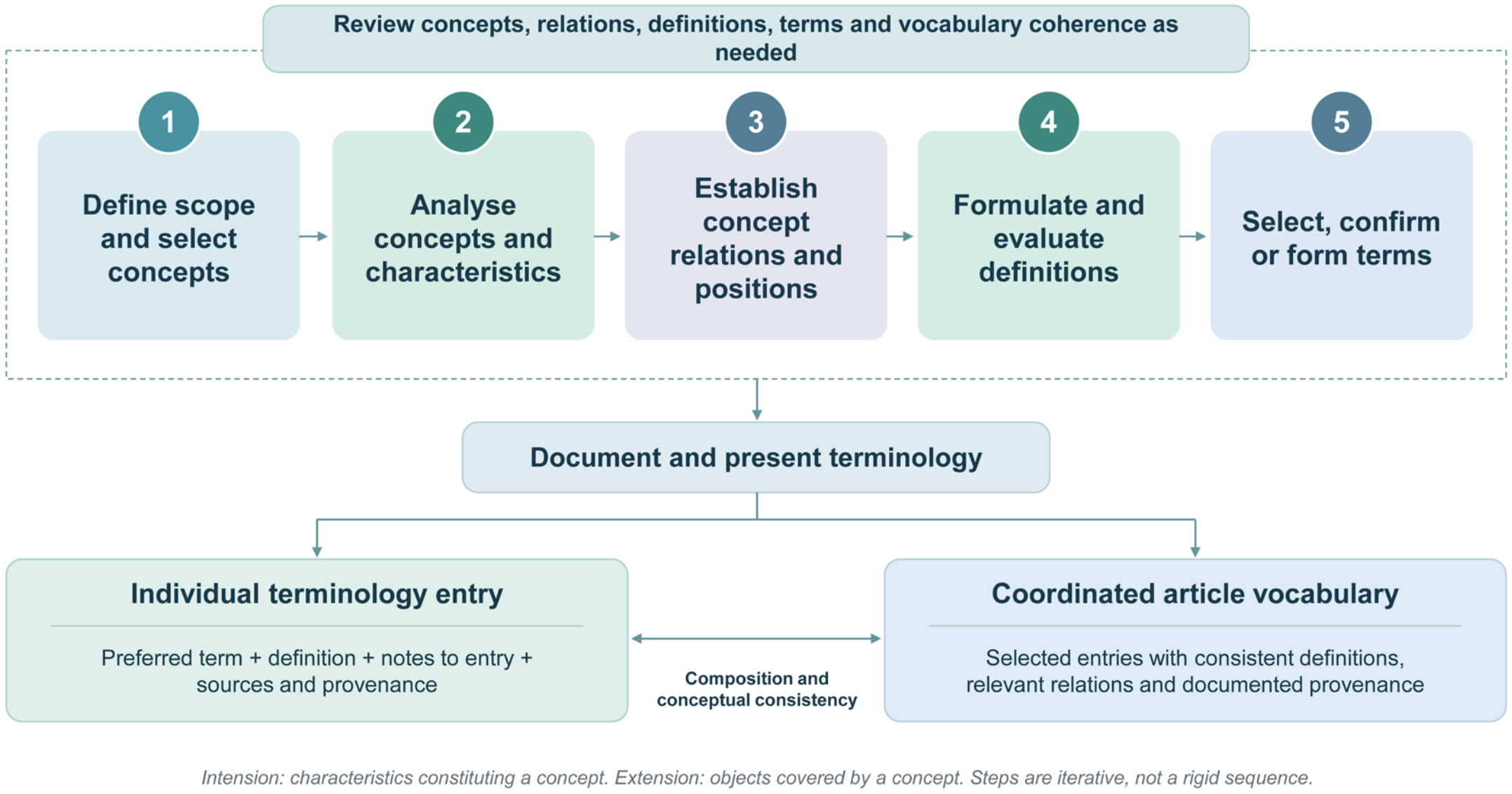

**Figure 2. Developing the article’s vocabulary: a concept-oriented approach.**

The authors’ workflow is informed by the methodological provisions of ISO 704:2000 and the accessible portions of ISO 704:2022 [16,17] and adapted to the glossary’s selective scope. It is neither an ISO-prescribed flowchart nor a claim of formal conformance.

**Table 1. Glossary of concepts in the proposed framework**

| Term | Definition | Notes to entry | Source and formulation status |
| --- | --- | --- | --- |
| **health (human)** | a state of complete physical, mental and social well-being and not merely the absence of disease or infirmity. | Note 1 to entry: The qualifier (human) is editorial and is not part of the World Health Organization (WHO) wording. | Established; WHO wording reproduced verbatim after omission of “Health is”<br>Sources: [18] |
| **epidemiology** | the study of the distribution and determinants of health-related states or events in specified populations, and the application of this study to control of health problems | Note 1 to entry: The definition refers to "specified populations" in a health-related context; its accompanying gloss describes distribution by "classes of persons affected." The wording does not by itself establish that digital or sociotechnical populations belong within the established scope of epidemiology. | Established; adopted verbatim<br>Sources: [8] |
| **sociotechnical system** | open system comprising interdependent human, organizational and technical elements whose interactions with one another and with their environment shape system functioning, adaptation and outcomes | Note 1 to entry: Human and organizational elements are analytically distinguishable aspects of the social dimension. Social–technical relationships vary by context and level of analysis.<br>Note 2 to entry: Structural, organizational, technological, epistemic and cultural determinant pathways are a proposed, non-exhaustive analytical classification informed by Lipskiy and Flowerday [5], not mutually exclusive system components. | Established concept; authors’ synthesized definition<br>Sources: [1], [2], [3], [4], [5] |
| **sociotechnical epidemiology**<br>**Abbreviation: STE** | science and practice of studying the distribution and determinants of states and events in defined populations of sociotechnical systems or their human, organizational or technical elements, and of applying this knowledge to prevention, control and the evaluation of interventions | Note 1 to entry: Sociotechnical systems or their human, organizational or technical elements may serve as units of analysis. These analyses examine how social and technical conditions and their relationships shape events and intervention effects. A population does not necessarily consist of people. Multilevel studies specify the populations, units of analysis and relationships between levels (see population (sociotechnical epidemiology)).<br>Note 2 to entry: “Distribution” refers to the frequency and pattern of states and events by time, place and | Proposed; authors’ formulation<br>Sources: [8], [2], [3], [4] |

| Term | Definition | Notes to entry | Source and formulation status |
| --- | --- | --- | --- |
| | | characteristics of units within a defined population; “determinants” are factors that influence their occurrence; and “control” refers to preventing or reducing adverse states and events and their consequences.<br>Note 3 to entry: Outcomes may be instrumental or humanistic and may occur at technical, organizational, societal and human levels. Societal outcomes affect essential services across communities, critical infrastructure, institutions, the economy and public trust. Human outcomes affect the health and well-being of individuals and populations. Evaluation considers intended and unintended benefits and harms, including consequences for human health and well-being. Within this framework, a power failure that disrupts clinical services is a relevant sociotechnical event. Its inclusion in cyber epidemiology additionally requires a cybersecurity-related state or event originating in or propagating through information and communication technologies (ICT), such as a loss of ICT availability caused by the outage. The mere use of ICT by the affected service is insufficient. | |
| **cyber epidemiology** | science and practice, within sociotechnical epidemiology, of studying the distribution and determinants of cybersecurity-related states and events originating in or propagating through information and communication technologies in defined populations of sociotechnical systems or their human, organizational or technical elements, and of applying this knowledge to their prevention, | Note 1 to entry: Inclusion does not depend on whether an event is intentional or unintentional. Malicious attacks, accidental failures and AI-related failures fall within scope when they constitute cybersecurity-related states or events originating in or propagating through ICT. The expressions “originating in” and “propagating through” describe the states or events under study, not the provenance or transmission of the data used to study them. The use of digitally generated or collected data alone therefore does not establish inclusion in cyber epidemiology (compare digital epidemiology). | Proposed; authors' formulation (term in published use)<br>Sources: [10] |

| Term | Definition | Notes to entry | Source and formulation status |
| --- | --- | --- | --- |
| | containment and control, and to the evaluation of interventions | Note 2 to entry: Application extends over short-, medium- and long-term horizons, from technical containment and organizational recovery to societal risk management and the protection of human health and well-being. Evaluation considers intended and unintended benefits and harms. | |
| **AI epidemiology** | science and practice, within sociotechnical epidemiology, of studying the distribution and determinants of AI-related states and events in defined populations of sociotechnical systems or their human, organizational or technical elements, and of applying this knowledge to prevention and control, to the improvement of AI deployment and use, to informing governance and to the evaluation of interventions | Note 1 to entry: Units may include AI systems, model versions, deployments, organizations and people. Exposure to AI may be ambient, through algorithmic curation and AI-mediated institutional decisions, or personal, through direct use [11]. Unit identity and population eligibility are specified for each investigation. Depending on the specified unit-identity and eligibility rules, a model update may change a unit's attributes, introduce a new unit or change population membership.<br>Note 2 to entry: Depending on the research question and causal structure, AI-related variables may act as exposures, confounders, mediators or effect modifiers [11]; these roles are not inherent properties of AI. AI-related states and events that are cybersecurity-related and originate in or propagate through ICT also fall within cyber epidemiology. Biased allocation or harmful advice may occur without a cybersecurity violation and therefore do not necessarily fall within cyber epidemiology.<br>Note 3 to entry: Technical outcomes, organizational and service outcomes, societal outcomes, and human outcomes are distinguished, and the connections between them are investigated rather than presumed. Interference occurs when an intervention or exposure assigned to or experienced by one unit affects another unit's outcome. Shared exposure to a common system, | Proposed; authors' formulation<br>Sources: [11] |

| Term | Definition | Notes to entry | Source and formulation status |
| --- | --- | --- | --- |
| | | policy or model update does not, by itself, establish interference. | |
| **AI as a systemic determinant** | AI considered as a factor shaping the functioning and outcomes of a sociotechnical system through its effects on human, organizational and technical elements and their interactions | Note 1 to entry: AI may shape conditions under which states and events occur and capacities for prevention and control. Its effects depend on context and may be mediated or modified by other determinants. | Proposed; authors' synthesis<br>Sources: [19], [20] |
| **digital epidemiology** | science and practice of studying the distribution and determinants of health-related states and events in specified populations using digitally generated or collected data, and of applying this knowledge to prevention and control. | Note 1 to entry: This data-based orientation may overlap with STE, cyber epidemiology or AI epidemiology when health-related phenomena are investigated. | Established term; adapted definition, not verbatim<br>Sources: [12], [8] |
| **population (sociotechnical epidemiology)** | collection of units, each a sociotechnical system or one of its human, organizational or technical elements, defined by explicit membership criteria, spatial or operational boundaries and an observation period | Note 1 to entry: Units are defined using consistent criteria within a study but need not be identical; for example, a population may comprise hospital information systems from different vendors. Studies involving several levels specify the units and populations at each level and the relationships between levels, such as devices nested within hospitals in a specified region. Units may be people but need not be. System boundaries and population boundaries need not coincide.<br>Note 2 to entry: A population at risk comprises the units eligible to experience a specified state or event during the observation period. A collection of observed events, such as reported incidents, does not by itself identify the population at risk from which those events arose. Estimating incidence rates or risk requires an appropriate denominator and corresponding counts of newly occurring events or affected units, consistent with the population, outcome definition, observation | Established concept; adapted<br>Sources: [8] |

| Term | Definition | Notes to entry | Source and formulation status |
| --- | --- | --- | --- |
| | | period and measure being estimated, together with adequate ascertainment.<br>Note 3 to entry: Population membership may change as units enter or leave under the study’s unit-identity and eligibility rules, for example when devices or software instances are added or retired or when organizations merge. An attribute change, such as a software update, does not necessarily change membership. For incidence-rate estimation in dynamic populations, denominators can be expressed as accumulated time at risk, such as device-time, analogous to person-time. | |
| **informatics** | integrative scientific discipline connecting domain knowledge with information and computing sciences | Note 1 to entry: Informatics translates institutional and domain-specific missions into computable knowledge and governed information systems, supporting information that is accessible, interoperable, intelligible, secure and fit for decision-making by relevant professionals, authorities, individuals and communities. | Established term; authors' cross-domain adaptation<br>Sources: [21], [22] |
| **digital mission engineering**<br>**Abbreviation: DME** | interdisciplinary, model-based engineering process that treats the mission as the primary system of interest and uses interconnected digital models, simulations and operational data to coordinate capabilities toward intended mission outcomes, maintaining traceability from mission objectives through requirements, architecture, implementation, testing and operations | Note 1 to entry: In the proposed framework, digital mission engineering connects mission objectives with requirements, architecture and evaluation; informatics connects domain knowledge with information methods and systems; and sociotechnical epidemiology provides population-based inquiry into states, events, determinants and intervention effects. | Authors' synthesized definition<br>Sources: [23], [24], [21] |
| **three-level prevention framework (sociotechnical risks)** | framework organizing measures into primary, secondary and tertiary prevention to prevent the onset of adverse states or events, detect and address them early to limit progression | Note 1 to entry: Primary prevention comprises measures intended to prevent the onset of the specified adverse state or event by addressing determinants and their combined and interacting influences. | Authors' adaptation and extension<br>Sources: [25], [26], [5] |

| Term | Definition | Notes to entry | Source and formulation status |
| --- | --- | --- | --- |
| | or spread, and manage established effects to prevent further damage and support recovery | Note 2 to entry: Secondary prevention comprises early detection of the specified adverse state or event and timely intervention to limit its progression, spread or consequences.<br>Note 3 to entry: Tertiary prevention comprises measures to manage established effects of the specified adverse state or event, prevent complications or further damage, and support recovery of affected people, communities, organizations or technical systems.<br>Note 4 to entry: In the proposed framework, primary, secondary and tertiary prevention are associated with the broad functions of preventing, detecting and managing adverse states and events, respectively. This association is functional rather than a strict correspondence between sequential phases: secondary prevention combines detection with early intervention, while tertiary prevention includes management of established effects and support for recovery. Emergency preparedness develops capabilities needed across all three levels. | |
| **public health preparedness framework for systemic AI risks** | framework coordinating pre-deployment assurance, post-deployment surveillance and early intervention, and response, remediation and learning to address AI-related risks that can affect populations across interconnected sociotechnical systems | Note 1 to entry: The framework addresses population-level exposure, cascade propagation, unequal vulnerability, delayed recognition and coordination needs beyond a single institution.<br>Note 2 to entry: The framework applies public health preparedness functions to AI-related risks; it does not imply biological equivalence between AI failures and infectious disease or automatic applicability of outbreak law to AI incidents.<br>Note 3 to entry: The published healthcare AI application provides the source formulation; extension across sociotechnical domains is proposed in this glossary. | Authors proposed cross-domain extension of a published healthcare AI framework<br>Sources: [5] |

Formulation status distinguishes established from proposed concepts and terms, and indicates whether each definition is adopted, adapted, synthesized or an original authors’ formulation. Supplementary Table S1 provides detailed definition–source traceability, including supporting source content, source editions and available locators, authors’ adaptations and conceptual contributions, and verification status.

Table 2 compares the four fields by what principally distinguishes them. Digital epidemiology is defined mainly by its data orientation; cyber and AI epidemiology by the phenomena investigated; and STE by its proposed integrative, population-based scope across human, organizational and technical units and levels. The fields share methods and overlap in practice. Epidemiological approaches to technological phenomena predate this proposal, including computer-virus modeling, operational cyber epidemiology and the epidemiology of AI [9–11]. The contribution of STE is to bring such inquiry into a common epidemiological frame oriented by human health and well-being. Within this frame, population-level evidence, such as rates with appropriate denominators, comparisons across subpopulations and evaluations of interventions, can support situational awareness and inform governance. How these fields might be organized in practice is beyond the scope of this glossary.

For example, Salathé distinguishes digital epidemiology using any digital data from a narrower definition restricted to data not generated for epidemiological purposes [12]. Cyber epidemiology has also been used for health phenomena in digitally mediated environments [27], alongside its operational ransomware usage [10]. This glossary adopts the broad data orientation and a cybersecurity-related scope, respectively.

**Table 2. Comparative profile of sociotechnical epidemiology and related fields**

| Dimension | Sociotechnical epidemiology (STE) | Digital epidemiology | Cyber epidemiology | AI epidemiology |
| --- | --- | --- | --- | --- |
| **Conceptual status** | Proposed integrative field | Established field | Proposed formulation; term in published use [10] | Proposed scope extending published use beyond human health [11] |
| **Primary focus** | States, events, determinants and intervention effects in sociotechnical systems | Health-related states and events investigated using digitally generated or collected data | Cybersecurity-related states and events originating in or propagating through ICT, regardless of intent | AI-related states, events, exposures and intervention effects |
| **Population and units** | Defined populations of sociotechnical systems or their human, organizational or technical elements | Specified populations, usually of people; digital records provide observations, not necessarily study units | Defined populations of devices, software instances, systems, organizations or affected people | Defined populations of AI systems, model versions, deployments, organizations or people |

| Dimension | Sociotechnical epidemiology (STE) | Digital epidemiology | Cyber epidemiology | AI epidemiology |
| --- | --- | --- | --- | --- |
| **Distinctive orientation** | Integrates population-based inquiry across interacting elements and levels, oriented by human health and well-being | Distinguished principally by digitally generated or collected data | Distinguished by the phenomena studied, not by the data used | Distinguished by AI-related phenomena; unit identity and population membership may change with model updates |
| **Overlaps** | Encompasses cyber and AI epidemiology within the proposed framework | Overlaps with STE, cyber and AI epidemiology when health-related phenomena are investigated | Overlaps with AI epidemiology where AI-related states and events are cybersecurity-related | Overlaps with cyber epidemiology under that criterion; biased allocation or harmful advice may fall outside cyber epidemiology |

*Note: Comparison synthesized from the definitions and notes in Table 1. The fields overlap; the table describes conceptual orientations, not exclusive domains or institutional responsibilities.*

For illustration, consider ransomware-related loss of electronic health record availability among eligible hospitals in a region during one year. The population includes every eligible hospital, whether or not an incident is reported. Each hospital’s first confirmed ransomware-related interruption is the event; hospital-years at risk accumulate until that event or the end of that hospital’s observation. If 12 first events occur over 400 hospital-years at risk, the rate is 3 per 100 hospital years. Incident records alone cannot supply this denominator. The event places the study within cyber epidemiology; STE also examines how technical conditions and organizational responses relate to continuity of care and intervention effects. Patient harm requires separate evidence.

## Scope and limitations

The glossary establishes conceptual building blocks rather than a comprehensive theoretical architecture. It neither replaces established disciplinary vocabularies nor constitutes a formally standardized terminology. Institutional arrangements, governance responsibilities and operational coordination among technical, regulatory and public health actors require further development and are beyond the scope of this glossary. The proposed definitions and relationships remain open to critical examination, empirical application and refinement. Source verification establishes the traceability of adopted definitions and the conceptual grounding of adapted and proposed definitions; it does not constitute empirical validation of the proposed framework. The comparison with previous JECH glossaries is selective and intended to clarify conceptual positioning rather than provide an exhaustive review of epidemiological terminology. Full text of ISO 704:2022 was unavailable; detailed methodological attribution therefore draws on ISO 704:2000, as documented in Supplementary Table S1.

# Supplementary material

**Sociotechnical epidemiology: a proposed glossary for population-based inquiry and governance**

Nikolay Lipskiy, Stephen V. Flowerday, and Dmitri Kharchevnikov

## Supplementary Table S1. Definition provenance, source traceability and authors’ conceptual contributions

This table documents definition provenance and source traceability for the glossary in manuscript Table 1 and the terminology-development workflow in Figure 2.

Verification status distinguishes examined passages, author-confirmed support and limitations in edition or locator verification. Authors’ formulations are not external-source claims or empirical validation. ISO 704:2022 was partially examined; full text unavailable.

Supporting source content is summarized unless indicated otherwise. Source locator and edition limitations are identified in the corresponding records.

| Mapping ID / glossary concept | Definition component or characteristic | Supporting reference / access | Edition and source locator | Supporting source content | Nature of derivation | Authors’ adaptation or contribution | Verification status / limitation |
| --- | --- | --- | --- | --- | --- | --- | --- |
| M-001 | STE-01 | health (human) | WHO health definition; editorial qualifier and removal of “Health is” | [18] World Health Organization. Constitution of the World Health Organization. In: Basic documents. 45th ed., suppl. Geneva: World Health Organization, 2006:1–18. | Preamble, p. 1 (Basic Documents, 45th ed., Supplement 2006) | Adopted 1946, in force 7 April 1948. Defines health; preamble links health of all peoples to peace and security and calls unequal development a common danger. | Verbatim adoption with editorial modification | Qualifier (human) is editorial; omission of introductory words. | Verified by authors — verbatim |
| M-002 | STE-01 | health (human) | Qualifier (human) is editorial; omission of introductory words. | Authors’ formulation (manuscript Table 1) | Not applicable | Authors’ formulation; no external source asserted | Editorial modification / adaptation / proposal | Qualifier (human) is editorial; omission of introductory words. | Authors’ original formulation / contribution |

| Mapping ID / glossary concept | Definition component or characteristic | Supporting reference / access | Edition and source locator | Supporting source content | Nature of derivation | Authors’ adaptation or contribution | Verification status / limitation |
| --- | --- | --- | --- | --- | --- | --- | --- |
| M-003 \| STE-02 \| epidemiology | Epidemiology definition and scope of specified populations | [8] Last JM, ed. A dictionary of epidemiology. 4th ed. New York: Oxford University Press, 2001. | p. 62, entry "Epidemiology" | IEA dictionary, fourth edition (2001), entry "Epidemiology": the study of the distribution and determinants of health-related states or events in specified populations, and the application of this study to control of health problems. Gloss: specified populations are those with identifiable characteristics such as precisely defined numbers; health-related states and events include provision and use of health services. The entry records that the definition broadened over about 50 years from communicable disease epidemics to all phenomena related to health in populations. | Verbatim adoption | Note limits interpretation to the cited health-related context; no extension implied by source. | Verified by authors — verbatim |
| M-004 \| STE-02 \| epidemiology | Note limits interpretation to the cited health-related context; no extension implied by source. | Authors’ formulation (manuscript Table 1) | Not applicable | Authors’ formulation; no external source asserted | Editorial modification / adaptation / proposal | Note limits interpretation to the cited health-related context; no extension implied by source. | Authors’ original formulation / contribution |
| M-005 \| STE-03 \| sociotechnical system | Social–technical interdependence | [1] Trist EL, Bamforth KW. Some social and psychological consequences of the longwall method of coal-getting: an examination of the psychological situation and defences of a work group in relation to the social structure and technological content of the work system. Hum Relat 1951;4:3–38. doi:10.1177/001872675100400101 https://doi.org/10.1177/001872675100400101 | Printed pp. 5 and 11: opening account of the work group as a sociotechnical system (p. 5); discussion preceding section 2, ‘The Technological Features of the Longwall Cycle’ (p. 11). https://www.uv.es/gonzalev/PSI%20ORG%2006-07/ARTICULOS%20RRHH%20SOCIOTEC/Trist%20Long%20Wall%20Method%20HR%201951.pdf | Work organisation comprises a technological system and a social structure of occupational roles. Its social and psychological aspects are considered in relation to engineering conditions and the behaviour of the technological system in its environment. | Conceptual grounding | Integrates open-system properties, human/organizational/technical elements, interaction, adaptation and outcomes; five pathways are analytical, not components. | Supporting passages and locators checked in a reproduction of the published article; conceptual grounding for the authors’ synthesis. |

| Mapping ID / glossary concept | Definition component or characteristic | Supporting reference / access | Edition and source locator | Supporting source content | Nature of derivation | Authors’ adaptation or contribution | Verification status / limitation |
| --- | --- | --- | --- | --- | --- | --- | --- |
| M-006 \| STE-03 \| sociotechnical system | Open systems and environmental interaction | [2] Emery FE. Characteristics of socio-technical systems. In: Davis LE, Taylor JC, eds. Design of jobs. Vol II. Harmondsworth: Penguin Books, 1972:157–86. | Precise supporting passage locator unavailable. | Author-confirmed support for: Open systems and environmental interaction. Precise passage not documented. | Conceptual grounding | Integrates open-system properties, human/organizational/technical elements, interaction, adaptation and outcomes; five pathways are analytical, not components. | Conceptual support confirmed by authors; cited edition, supporting passage and precise locator not confirmed in the documented source examination. |
| M-007 \| STE-03 \| sociotechnical system | Interdependent social and technical elements; functioning and adaptation | [3] Baxter G, Sommerville I. Socio-technical systems: from design methods to systems engineering. Interact Comput 2011;23:4–17. doi:10.1016/j.intcom.2010.07.003 https://doi.org/10.1016/j.intcom.2010.07.003 | Printed p. 5, section 2, ‘Socio-technical systems design’: opening paragraphs and five characteristics of open sociotechnical systems. https://resources.careered.com/LCMSFileSharePreview/Resources/AdobePDF/MGMT607_U2_DB_Article.pdf | Sociotechnical systems have interdependent parts and interdependent social and technical subsystems. They adapt to external environments, and their performance depends on considering the social and technical subsystems together. | Conceptual grounding | Integrates open-system properties, human/organizational/technical elements, interaction, adaptation and outcomes; five pathways are analytical, not components. | Supporting passages and locators checked against the published article; conceptual grounding for the authors’ synthesis. |
| M-008 \| STE-03 \| sociotechnical system | Social–technical relationships; instrumental and humanistic outcomes | [4] Sarker S, Chatterjee S, Xiao X, et al. The sociotechnical axis of cohesion for the IS discipline: its historical legacy and its continued relevance. MIS Q 2019;43:695–719. doi:10.25300/MISQ/2019/13747 https://doi.org/10.25300/MISQ/2019/13747 | Author manuscript uploaded 3 February 2019: Introduction, paragraph beginning ‘Broadly speaking’; ‘The Sociotechnical Perspective and IS’, subsection ‘Origins and the Adoption of the Sociotechnical Perspective in IS’, discussion around Figure 1. Published-edition locator remains to be confirmed. https://www.researchgate.net/publication/330840154_The_Sociotechnical_Axis_of_Cohesion_for_the_is_Discipline_Its_Historical_Legacy_and_its_Continued_Relevance1 | The sociotechnical perspective examines outcomes arising from interactions between technical artefacts and individuals or collectives in their social contexts. It considers instrumental outcomes, such as productivity, and humanistic outcomes, such as well-being and job satisfaction. | Conceptual grounding | Integrates open-system properties, human/organizational/technical elements, interaction, adaptation and outcomes; five pathways are analytical, not components. | Supporting argument checked in an author-posted manuscript. Corresponding passages and pagination in the published edition remain to be confirmed. |

| Mapping ID / glossary concept | Definition component or characteristic | Supporting reference / access | Edition and source locator | Supporting source content | Nature of derivation | Authors’ adaptation or contribution | Verification status / limitation |
| --- | --- | --- | --- | --- | --- | --- | --- |
| M-009 \| STE-03 \| sociotechnical system | Note 2: five determinant pathways, not system components | [5] Lipskiy N, Flowerday SV. Healthcare AI as critical digital health infrastructure: a public health preparedness framework for systemic risk. Future Internet 2026;18:232. doi:10.3390/fi18050232 https://doi.org/10.3390/fi18050232 | p. 2 (systemic risk; five pathways); pp. 2-3; p. 9 and Table 1 (adapted constructs); p. 11, Figure 2 | Systemic healthcare AI risk: patient or population harm arising when AI-related failures move through interacting structural, organizational, technological, epistemic and cultural pathways (p. 2); examples of each pathway (p. 2); the pathways compound and reinforce one another (pp. 2-3; Figure 2, p. 11, where the epistemic pathway is labelled Knowledge and Learning). Table 1 adapts epidemiological constructs (epidemiology, etiology, agent, host, environment) to healthcare AI; epidemiology rendered as the study of the distribution and determinants of AI-related health hazards in specified populations and application to prevention and control (p. 9). Tripartite preparedness framework: primary prevention, secondary surveillance, tertiary response. | Adaptation of supporting note | Integrates open-system properties, human/organizational/technical elements, interaction, adaptation and outcomes; five pathways are analytical, not components. | Verified by authors — adaptation |
| M-010 \| STE-03 \| sociotechnical system | Integrates open-system properties, human/organizational/technical elements, interaction, adaptation and outcomes; five pathways are analytical, not components. | Authors’ formulation (manuscript Table 1) | Not applicable | Authors’ formulation; no external source asserted | Editorial modification / adaptation / proposal | Integrates open-system properties, human/organizational/technical elements, interaction, adaptation and outcomes; five pathways are analytical, not components. | Authors’ original formulation / contribution |

| Mapping ID / glossary concept | Definition component or characteristic | Supporting reference / access | Edition and source locator | Supporting source content | Nature of derivation | Authors’ adaptation or contribution | Verification status / limitation |
| --- | --- | --- | --- | --- | --- | --- | --- |
| M-011 \| STE-04 \| sociotechnical epidemiology; Abbreviation: STE | Distribution, determinants, defined populations and prevention/control; Note 2 | [8] Last JM, ed. A dictionary of epidemiology. 4th ed. New York: Oxford University Press, 2001. | p. 62, entry "Epidemiology" | IEA dictionary, fourth edition (2001), entry "Epidemiology": the study of the distribution and determinants of health-related states or events in specified populations, and the application of this study to control of health problems. Gloss: specified populations are those with identifiable characteristics such as precisely defined numbers; health-related states and events include provision and use of health services. The entry records that the definition broadened over about 50 years from communicable disease epidemics to all phenomena related to health in populations. | Adapted epidemiological structure | Proposes science and practice across populations of systems or their elements; includes intervention evaluation and four outcome levels; normative orientation is authors’ commitment. | Verified by authors — adaptation |
| M-012 \| STE-04 \| sociotechnical epidemiology; Abbreviation: STE | Sociotechnical systems tradition and open systems | [2] Emery FE. Characteristics of socio-technical systems. In: Davis LE, Taylor JC, eds. Design of jobs. Vol II. Harmondsworth: Penguin Books, 1972:157–86. | Precise supporting passage locator unavailable. | Author-confirmed support for: Sociotechnical systems tradition and open systems. Precise passage not documented. | Conceptual grounding | Proposes science and practice across populations of systems or their elements; includes intervention evaluation and four outcome levels; normative orientation is authors’ commitment. | Conceptual support confirmed by authors; cited edition, supporting passage and precise locator not confirmed in the documented source examination. |
| M-013 \| STE-04 \| sociotechnical epidemiology; Abbreviation: STE | Interacting sociotechnical elements | [3] Baxter G, Sommerville I. Socio-technical systems: from design methods to systems engineering. Interact Comput 2011;23:4–17. doi:10.1016/j.intcom.2010.07.003 https://doi.org/10.1016/j.intcom.2010.07.003 | Printed p. 5, section 2, ‘Socio-technical systems design’: opening paragraphs and five characteristics of open sociotechnical systems. https://resources.careered.com/LCMSFileSharePreview/Resources/AdobePDF/MGMT607_U2_DB_Article.pdf | Sociotechnical systems have interdependent parts and interdependent social and technical subsystems. They adapt to external environments, and their performance depends on considering the social and technical subsystems together. | Conceptual grounding | Proposes science and practice across populations of systems or their elements; includes intervention evaluation and four outcome levels; normative orientation is authors’ commitment. | Supporting passages and locators checked against the published article; conceptual grounding for the authors’ synthesis. |

| Mapping ID / glossary concept | Definition component or characteristic | Supporting reference / access | Edition and source locator | Supporting source content | Nature of derivation | Authors’ adaptation or contribution | Verification status / limitation |
| --- | --- | --- | --- | --- | --- | --- | --- |
| M-014 \| STE-04 \| sociotechnical epidemiology; Abbreviation: STE | Instrumental and humanistic outcomes; system relationships | [4] Sarker S, Chatterjee S, Xiao X, et al. The sociotechnical axis of cohesion for the IS discipline: its historical legacy and its continued relevance. MIS Q 2019;43:695–719. doi:10.25300/MISQ/2019/13747 https://doi.org/10.25300/MISQ/2019/13747 | Author manuscript uploaded 3 February 2019: Introduction, paragraph beginning ‘Broadly speaking’; ‘The Sociotechnical Perspective and IS’, subsection ‘Origins and the Adoption of the Sociotechnical Perspective in IS’, discussion around Figure 1. Published-edition locator remains to be confirmed. https://www.researchgate.net/publication/330840154_The_Sociotechnical_Axis_of_Cohesion_for_the_is_Discipline_Its_Historical_Legacy_and_its_Continued_Relevance1 | The sociotechnical perspective examines outcomes arising from interactions between technical artefacts and individuals or collectives in their social contexts. It considers instrumental outcomes, such as productivity, and humanistic outcomes, such as well-being and job satisfaction. | Conceptual grounding | Proposes science and practice across populations of systems or their elements; includes intervention evaluation and four outcome levels; normative orientation is authors’ commitment. | Supporting argument checked in an author-posted manuscript. Corresponding passages and pagination in the published edition remain to be confirmed. |
| M-015 \| STE-04 \| sociotechnical epidemiology; Abbreviation: STE | Proposes science and practice across populations of systems or their elements; includes intervention evaluation and four outcome levels; normative orientation is authors’ commitment. | Authors’ formulation (manuscript Table 1) | Not applicable | Authors’ formulation; no external source asserted | Editorial modification / adaptation / proposal | Proposes science and practice across populations of systems or their elements; includes intervention evaluation and four outcome levels; normative orientation is authors’ commitment. | Authors’ original formulation / contribution |

| Mapping ID / glossary concept | Definition component or characteristic | Supporting reference / access | Edition and source locator | Supporting source content | Nature of derivation | Authors’ adaptation or contribution | Verification status / limitation |
| --- | --- | --- | --- | --- | --- | --- | --- |
| M-016 | STE-05 | cyber epidemiology | Published use of cyber epidemiology; case definitions and ontology mapping | [10] Flowerday SV, Lipskiy N, Furnell S, et al. Bending the curve: operational cyber epidemiology for ransomware. Computers & Security 2026;167:104922. doi:10.1016/j.cose.2026.104922<br>10.1016/j.cose.2026.104922 | Title and abstract; Table 2 (case definitions); Table 4 (ontology mapping) | Cyber SEIR for ransomware; separates propagation state from observation status; case definitions anchored in UNDRR-ISC HIP codes and ISO 5477; EEIs. | Conceptual grounding; proposed definition | Proposed ICT-origin or propagation boundary, cybersecurity relevance regardless of intent, population definition and intervention evaluation; not claimed as original published definition. | Verified by authors — conceptual grounding |
| M-017 | STE-05 | cyber epidemiology | Proposed ICT-origin or propagation boundary, cybersecurity relevance regardless of intent, population definition and intervention evaluation; not claimed as original published definition. | Authors’ formulation (manuscript Table 1) | Not applicable | Authors’ formulation; no external source asserted | Editorial modification / adaptation / proposal | Proposed ICT-origin or propagation boundary, cybersecurity relevance regardless of intent, population definition and intervention evaluation; not claimed as original published definition. | Authors’ original formulation / contribution |
| M-018 | STE-06 | AI epidemiology | Published AI epidemiology; personal and ambient exposure; causal roles | [11] Parikh H, McCormick T, Johnson EK, et al. The epidemiology of artificial intelligence. Nature Health 2026;1:1173–82. doi:10.1038/s44360-026-00188-w<br>https://doi.org/10.1038/s44360-026-00188-w | Published article: Abstract. Detailed exposure distinctions and causal roles: arXiv:2604.14086v1, sections 2.2–2.3. The corresponding published full-text locator remains to be confirmed.<br>https://arxiv.org/html/2604.14086v1 | The published abstract distinguishes ambient exposure through algorithmic curation and institutional decisions from personal AI use. Preprint sections 2.2–2.3 develop this distinction and discuss AI as exposure, confounder, mediator or effect modifier according to the research question. These passages ground, but do not establish, the glossary’s wider STE extension. | Conceptual grounding; proposed scope extension | Extends scope to AI systems and other sociotechnical units; four outcome levels; unit identity rules and interference distinction. | Published abstract and specified preprint passages checked. Corresponding published full-text passages and locators remain to be confirmed. |

| Mapping ID / glossary concept | Definition component or characteristic | Supporting reference / access | Edition and source locator | Supporting source content | Nature of derivation | Authors’ adaptation or contribution | Verification status / limitation |
|---|---|---|---|---|---|---|---|
| M-019 \| STE-06 \| AI epidemiology | Extends scope to AI systems and other sociotechnical units; four outcome levels; unit identity rules and interference distinction. | Authors’ formulation (manuscript Table 1) | Not applicable | Authors’ formulation; no external source asserted | Editorial modification / adaptation / proposal | Extends scope to AI systems and other sociotechnical units; four outcome levels; unit identity rules and interference distinction. | Authors’ original formulation / contribution |
| M-020 \| STE-07 \| AI as a systemic determinant | AI effects on sociotechnical functioning and outcomes | [19] OECD. Artificial intelligence in society. Paris: OECD Publishing, 2019. doi:10.1787/eedfee77-en<br>https://doi.org/10.1787/eedfee77-en | Executive summary | Cross-sector and organizational implications of AI; contextual benefits and risks. | Conceptual grounding | AI as systemic determinant through interacting elements, rather than solely digital determinant of human health. | Verified by authors — conceptual grounding |
| M-021 \| STE-07 \| AI as a systemic determinant | AI system characteristics and context of use | [20] OECD. OECD framework for the classification of AI systems. OECD Digital Economy Papers, No. 323. Paris: OECD Publishing, 2022. doi:10.1787/cb6d9eca-en<br>https://doi.org/10.1787/cb6d9eca-en | Abstract | Classification of AI systems according to characteristics and context; context-dependent implications. | Conceptual grounding | AI as systemic determinant through interacting elements, rather than solely digital determinant of human health. | Verified by authors — conceptual grounding |
| M-022 \| STE-07 \| AI as a systemic determinant | AI as systemic determinant through interacting elements, rather than solely digital determinant of human health. | Authors’ formulation (manuscript Table 1) | Not applicable | Authors’ formulation; no external source asserted | Editorial modification / adaptation / proposal | AI as systemic determinant through interacting elements, rather than solely digital determinant of human health. | Authors’ original formulation / contribution |
| M-023 \| STE-08 \| digital epidemiology | Digital data orientation; broad and narrow definitions | [12] Salathé M. Digital epidemiology: what is it, and where is it going? Life Sciences, Society and Policy 2018;14:1. doi:10.1186/s40504-017-0065-7<br>10.1186/s40504-017-0065-7 | p. 2 (broad and narrow definitions) | Broad definition (epidemiology using digital data) and narrow definition (data not generated for epidemiological purposes); private data ownership as main weakness. | Adaptation | Combines epidemiological structure with digitally generated or collected data; distinguishes data orientation from phenomenon-based fields. | Verified by authors — adaptation |

| Mapping ID / glossary concept | Definition component or characteristic | Supporting reference / access | Edition and source locator | Supporting source content | Nature of derivation | Authors’ adaptation or contribution | Verification status / limitation |
| --- | --- | --- | --- | --- | --- | --- | --- |
| M-024 \| STE-08 \| digital epidemiology | Distribution, determinants, specified populations and control | [8] Last JM, ed. A dictionary of epidemiology. 4th ed. New York: Oxford University Press, 2001. | p. 62, entry "Epidemiology" | IEA dictionary, fourth edition (2001), entry "Epidemiology": the study of the distribution and determinants of health-related states or events in specified populations, and the application of this study to control of health problems. Gloss: specified populations are those with identifiable characteristics such as precisely defined numbers; health-related states and events include provision and use of health services. The entry records that the definition broadened over about 50 years from communicable disease epidemics to all phenomena related to health in populations. | Adaptation | Combines epidemiological structure with digitally generated or collected data; distinguishes data orientation from phenomenon-based fields. | Verified by authors — adaptation |
| M-025 \| STE-08 \| digital epidemiology | Combines epidemiological structure with digitally generated or collected data; distinguishes data orientation from phenomenon-based fields. | Authors’ formulation (manuscript Table 1) | Not applicable | Authors’ formulation; no external source asserted | Editorial modification / adaptation / proposal | Combines epidemiological structure with digitally generated or collected data; distinguishes data orientation from phenomenon-based fields. | Authors’ original formulation / contribution |
| M-026 \| STE-09 \| population (sociotechnical epidemiology) | Specified populations; membership and denominator foundations | [8] Last JM, ed. A dictionary of epidemiology. 4th ed. New York: Oxford University Press, 2001. | 4th ed., pp. 136–137, entry “Population”, sense 2; p. 62, “Epidemiology” | Population in the sampling sense permits units other than persons; epidemiology specifies populations. Broader STE membership criteria and unit-time are authors’ adaptations. | Adaptation | Explicit unit identity, membership, spatial/operational boundaries, observation period, dynamic membership and unit-time denominators. | Verified by authors — adaptation |

| Mapping ID / glossary concept | Definition component or characteristic | Supporting reference / access | Edition and source locator | Supporting source content | Nature of derivation | Authors’ adaptation or contribution | Verification status / limitation |
|---|---|---|---|---|---|---|---|
| M-027 \| STE-09 \| population (sociotechnical epidemiology) | Explicit unit identity, membership, spatial/operational boundaries, observation period, dynamic membership and unit-time denominators. | Authors’ formulation (manuscript Table 1) | Not applicable | Authors’ formulation; no external source asserted | Editorial modification / adaptation / proposal | Explicit unit identity, membership, spatial/operational boundaries, observation period, dynamic membership and unit-time denominators. | Authors’ original formulation / contribution |
| M-028 \| STE-10 \| informatics | Domain knowledge and governed information systems; mission relationship | [21] Lipskiy N, Flowerday SV. Toward healthcare system digital mission engineering: a multilevel health informatics framework for AI integration, demonstrated through cardiovascular risk management. Computers 2026;15:717. doi:10.3390/computers15100717 https://doi.org/10.3390/computers15100717 | Box 2, p. 4 | DME formulation and healthcare informatics formulation. | Cross-domain adaptation | Generalizes healthcare-specific formulation to domains; explanatory mission and governance notes. | Verified by authors — adaptation |
| M-029 \| STE-10 \| informatics | Connection of domain knowledge with information and computing sciences | [22] Zhou L, Clack L. Introduction to healthcare informatics. 3rd ed. Chicago, IL: AHIMA Press, 2023. | 3rd ed., pp. 2–3, Figure 1.1 | Data-to-knowledge-to-action cycle; supports informatics adaptation. | Cross-domain adaptation | Generalizes healthcare-specific formulation to domains; explanatory mission and governance notes. | Verified by authors — adaptation |
| M-030 \| STE-10 \| informatics | Generalizes healthcare-specific formulation to domains; explanatory mission and governance notes. | Authors’ formulation (manuscript Table 1) | Not applicable | Authors’ formulation; no external source asserted | Editorial modification / adaptation / proposal | Generalizes healthcare-specific formulation to domains; explanatory mission and governance notes. | Authors’ original formulation / contribution |

| Mapping ID / glossary concept | Definition component or characteristic | Supporting reference / access | Edition and source locator | Supporting source content | Nature of derivation | Authors’ adaptation or contribution | Verification status / limitation |
|---|---|---|---|---|---|---|---|
| M-031 \| STE-11 \| digital mission engineering; Abbreviation: DME | Mission as primary system of interest; coordinated capabilities | [23] Dahmann J, Giachetti R, Hernandez A, et al. Mission engineering. In: SEBoK Editorial Board, ed. Guide to the Systems Engineering Body of Knowledge (SEBoK). Hoboken, NJ: The Trustees of the Stevens Institute of Technology, 2025. https://sebokwiki.org/wiki/Mission_Engineering (accessed Nov 2026). | Mission Engineering: “Definition of Mission Engineering”; “Implementing Mission Engineering” (live page consulted Nov 2026) | Mission engineering definition and implementation. | Synthesis | Integrates mission and digital engineering, digital models, simulation and operational data, lifecycle traceability. | Verified by authors — synthesis; live webpage examined; historical 2025 revision not established. |
| M-032 \| STE-11 \| digital mission engineering; Abbreviation: DME | Model-based mission architecture and lifecycle traceability | [24] Office of the Under Secretary of Defense for Research and Engineering. Mission architecture style guide. Version 1.0. Washington, DC: US Department of Defense, 2025. | v1.0, §§1.1, 2.1, 4.2, 6, 6.1; printed pp. 1, 3, 20, 41–43 (PDF pp. 9, 11, 28, 49–51) | Mission architecture, modeling and traceability. | Synthesis | Integrates mission and digital engineering, digital models, simulation and operational data, lifecycle traceability. | Verified by authors — synthesis |
| M-033 \| STE-11 \| digital mission engineering; Abbreviation: DME | Digital models, simulation, operational data; mission-oriented integration | [21] Lipskiy N, Flowerday SV. Toward healthcare system digital mission engineering: a multilevel health informatics framework for AI integration, demonstrated through cardiovascular risk management. Computers 2026;15:717. doi:10.3390/computers15100717 https://doi.org/10.3390/computers15100717 | Section 1.2, p. 3 | DME formulation and healthcare informatics formulation. | Synthesis | Integrates mission and digital engineering, digital models, simulation and operational data, lifecycle traceability. | Verified by authors — synthesis |
| M-034 \| STE-11 \| digital mission engineering; Abbreviation: DME | Integrates mission and digital engineering, digital models, simulation and operational data, lifecycle traceability. | Authors’ formulation (manuscript Table 1) | Not applicable | Authors’ formulation; no external source asserted | Editorial modification / adaptation / proposal | Integrates mission and digital engineering, digital models, simulation and operational data, lifecycle traceability. | Authors’ original formulation / contribution |

| Mapping ID / glossary concept | Definition component or characteristic | Supporting reference / access | Edition and source locator | Supporting source content | Nature of derivation | Authors’ adaptation or contribution | Verification status / limitation |
| --- | --- | --- | --- | --- | --- | --- | --- |
| M-035 \| STE-12 \| three-level prevention framework (sociotechnical risks) | Conventional primary, secondary and tertiary prevention | [25] Merck Manual Consumer Version. Three levels of prevention. https://www.merckmanuals.com/home/multimedia/table/three-levels-of-prevention (accessed 22 Nov 2026). | Table “Three Levels of Prevention” (consulted 22 Nov 2026) | Conventional primary, secondary and tertiary prevention. | Adaptation | Extends prevention principles to adverse sociotechnical states and events, without rigid phase correspondence. | Verified by authors — adaptation |
| M-036 \| STE-12 \| three-level prevention framework (sociotechnical risks) | Application of prevention levels to health disparities | [26] Joseph CLM, Williams LK, Ownby DR, et al. Applying epidemiologic concepts of primary, secondary, and tertiary prevention to the elimination of racial disparities in asthma. J Allergy Clin Immunol 2006;117:233–42. | Abstract and sections discussing primary, secondary and tertiary prevention | Application of prevention levels to asthma-related health disparities. | Adaptation | Extends prevention principles to adverse sociotechnical states and events, without rigid phase correspondence. | Verified by authors — adaptation |
| M-037 \| STE-12 \| three-level prevention framework (sociotechnical risks) | Cross-domain prevention and preparedness; functional alignment | [5] Lipskiy N, Flowerday SV. Healthcare AI as critical digital health infrastructure: a public health preparedness framework for systemic risk. Future Internet 2026;18:232. doi:10.3390/fi18050232 https://doi.org/10.3390/fi18050232 | Section 3.5, p. 8; Section 4.6, pp. 17–19; Table 4 and Figure 4 | Published healthcare AI preparedness framework; broader cross-domain application is authors’ proposal. | Conceptual grounding | Extends prevention principles to adverse sociotechnical states and events, without rigid phase correspondence. | Verified by authors — conceptual grounding |
| M-038 \| STE-12 \| three-level prevention framework (sociotechnical risks) | Extends prevention principles to adverse sociotechnical states and events, without rigid phase correspondence. | Authors’ formulation (manuscript Table 1) | Not applicable | Authors’ formulation; no external source asserted | Editorial modification / adaptation / proposal | Extends prevention principles to adverse sociotechnical states and events, without rigid phase correspondence. | Authors’ original formulation / contribution |
| M-039 \| STE-13 \| public health preparedness framework for systemic AI risks | Pre-deployment assurance, post-deployment surveillance and early intervention, response/remediation/learning | [5] Lipskiy N, Flowerday SV. Healthcare AI as critical digital health infrastructure: a public health preparedness framework for systemic risk. Future Internet 2026;18:232. doi:10.3390/fi18050232 https://doi.org/10.3390/fi18050232 | Section 3.5, p. 8; Section 4.6, pp. 17–19; Table 4 and Figure 4 | Published healthcare AI preparedness framework; broader cross-domain application is authors’ proposal. | Cross-domain extension | Extends healthcare AI preparedness to interconnected sociotechnical systems; no biological equivalence or automatic legal applicability. | Verified by authors — adaptation |

| Mapping ID / glossary concept | Definition component or characteristic | Supporting reference / access | Edition and source locator | Supporting source content | Nature of derivation | Authors’ adaptation or contribution | Verification status / limitation |
| --- | --- | --- | --- | --- | --- | --- | --- |
| M-040 \| STE-13 \| public health preparedness framework for systemic AI risks | Extends healthcare AI preparedness to interconnected sociotechnical systems; no biological equivalence or automatic legal applicability. | Authors’ formulation (manuscript Table 1) | Not applicable | Authors’ formulation; no external source asserted | Editorial modification / adaptation / proposal | Extends healthcare AI preparedness to interconnected sociotechnical systems; no biological equivalence or automatic legal applicability. | Authors’ original formulation / contribution |
| M-047 \| Methodology \| Figure 2 | Five interactive terminology activities and iteration; Figure 2 | [16] International Organization for Standardization. ISO 704:2000. Terminology work—Principles and methods. 2nd ed. Geneva: ISO, 2000. | Clause 5.6, pp. 14–15; §0.1; §5.5.1; §6.3.2; §7.3.1 | Concept selection, analysis of intension/extension, relations and concept position, definition formulation/evaluation, designations; review and repetition; documentation and coherence. | Methodological grounding; authors’ adapted workflow | Authors organize these principles into five activities, documentation and two outputs; not an ISO-prescribed flowchart. | Full text examined; edition-specific methodological grounding. |
| M-048 \| Methodology \| Figure 2 | Accessible contemporary concept-oriented principles | [17] International Organization for Standardization. ISO 704:2022. Terminology work—Principles and methods. 4th ed. Geneva: ISO, 2022. https://www.iso.org/standard/79077.html | §§3.1–3.3 pp. 1–2; §5.1 p. 3; §5.4.2 p. 5; §§5.4.4–5.4.5 p. 7 | Accessible terminology, concept and characteristic provisions only. | Contemporary contextual grounding | Use accessible 2022 principles; attribute detailed workflow to 2000. | Partially examined — access limitation |

# Supplementary Table S2. Conceptual positioning relative to neighbouring JECH glossaries

Selected JECH glossaries cited in the manuscript [13–15].

The comparison is a selective conceptual synthesis. It identifies questions relevant to STE, rather than asserting that the neighbouring glossaries failed to address them.

| Published glossary / access | Source locator | Scope and principal contribution | Relevant conceptual issue | Conceptual question / extension | Proposed STE contribution | Verification / comparison status |
| --- | --- | --- | --- | --- | --- | --- |
| [13] Krieger N. A glossary for social epidemiology. J Epidemiol Community Health 2001;55:693–700. doi:10.1136/jech.55.10.693 https://doi.org/10.1136/jech.55.10.693 | p. 693 (definition of social epidemiology; note on entry construction) | JECH Glossary article. Social epidemiology (named as such in English in 1950) is distinguished by its insistence on explicitly investigating social determinants of population distributions of health; entries are cast in relation to their significance for social epidemiology. | How to define a field by its distinctive determinant orientation. | Specify sociotechnical systems and constituent units as populations; investigate interacting determinants. | Builds on explicit determinant orientation; STE proposes populations of systems or constituent units and multilevel states/events, not a replacement for social epidemiology. | Source support documented; comparative interpretation is authors’ synthesis. |
| [14] Kawachi I, Subramanian SV, Almeida-Filho N. A glossary for health inequalities. J Epidemiol Community Health 2002;56:647–52. | p. 647 (purpose; inequality and inequity) | JECH Glossary organized around eight questions rather than alphabetical entries; argues a glossary must go beyond defining terms to acknowledge controversies (p. 647). Health inequality is a descriptive term for differences in health achievements of individuals and groups; health inequity refers to inequalities deemed unfair or stemming from injustice (p. 647). | Distinction between descriptive inequalities and normative judgments of inequity. | Distinguish evidence from ethical, legal and political judgment in sociotechnical governance. | Builds on the distinction between descriptive evidence and normative judgment; STE applies it to sociotechnical governance. | Source support documented; comparative interpretation is authors’ synthesis. |
| [15] Chiolero A, Buckeridge D. Glossary for public health surveillance in the age of data science. J Epidemiol Community Health 2020;74:612–6. doi:10.1136/jech-2018-211654 https://doi.org/10.1136/jech-2018-211654 | p. 612 (surveillance, purpose); pp. 614-5 (secondary use); p. 615 (source population, selectivity bias, surveillance bias) | JECH Glossary. Surveillance as ongoing systematic collection, analysis and interpretation of data integrated with timely dissemination for prevention and control, distinct from research by purpose (p. 612). Routinely collected data are often event based rather than population based, so denominators cannot easily be computed; selectivity bias (difficulty defining the source population of big data) is distinguished from selection bias (p. 615). Surveillance bias: differential detection intensity produces differences in observed frequency that need not reflect risk (p. 615). Designed versus organic data in secondary use (pp. 614-5). Syndromic surveillance and aberration detection. | Data availability, source population, selectivity and surveillance bias. | Distinguish reported cyber/AI events from defined populations at risk; extend inquiry to technical units. | Builds on source-population and surveillance-bias concepts; STE distinguishes observed technical events from populations at risk. | Source support documented; comparative interpretation is authors’ synthesis. |